\documentclass{article}
\usepackage{spconf,amsmath,graphicx,amsfonts,bm}

\usepackage{enumitem}
\setlist{nosep, leftmargin=14pt}

\usepackage{mwe} 
\usepackage{booktabs}
\usepackage{url}

\title{Low-COSDD: Unsupervised Denoising for Low-Intensity Microscopy}
\name{Benjamin Salmon$^{1, 2}$ \qquad Claire Gizowski$^{3}$ \qquad Oliver Hahn$^{3}$ \qquad Jan Funke$^1$}
\address{$^{1}$ Fondazione Human Technopole, Milan, Italy \\
    $^{2}$ The University of Manchester, Manchester, UK \\
    $^{3}$ Calico Life Sciences LLC, South San Francisco, CA, USA \\
    \url{https://github.com/krulllab/cosdd}
    }
\newcommand\FigVisResults{
\begin{figure*}[h]
    \centering
    \includegraphics[width=1\linewidth]{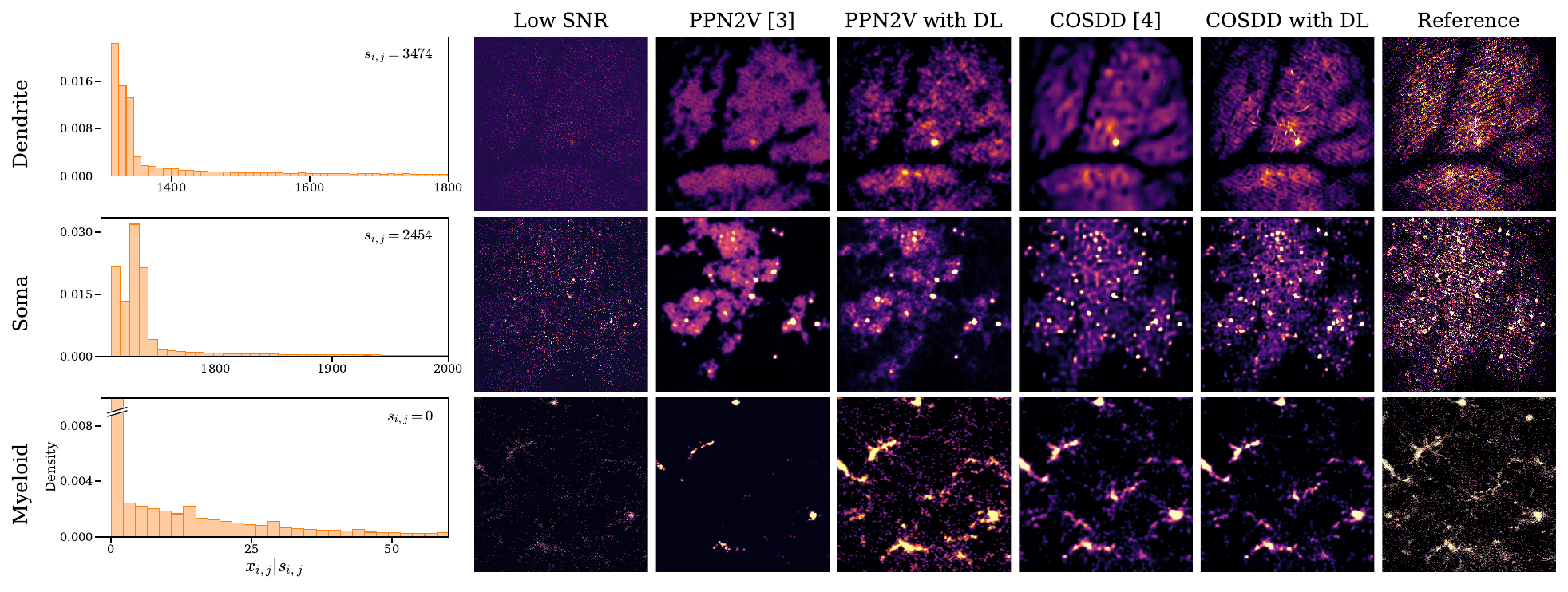}
\caption{Denoising of coarsely quantised, low-SNR two-photon data.
\textbf{Left:} histograms of noisy pixel intensities $x_{i,j}$ at the median signal intensity $s_{i,j}$ of each dataset.
$s_{i,j}$ lies beyond the range of noisy intensities because high-SNR reference images are brighter than low-SNR images.
Intensities are concentrated within a narrow range above the detection lower bound and clipped there (the first \textit{Myeloid} bin is truncated).
\textbf{Right:} low-SNR input; PPN2V and COSDD, each with the original continuous Gaussian (CG) noise model and the proposed discretised logistic (DL) noise model; and high-SNR reference.
With CG, COSDD over-smooths and loses fine structure, and PPN2V misses most of the structure in \textit{Myeloid}. With DL, both denoisers recover more detail.}
    \label{fig:visresults}
\end{figure*}
}

\newcommand\FigSimulated{
\begin{figure}[h]
    \centering
    \includegraphics[width=1\linewidth]{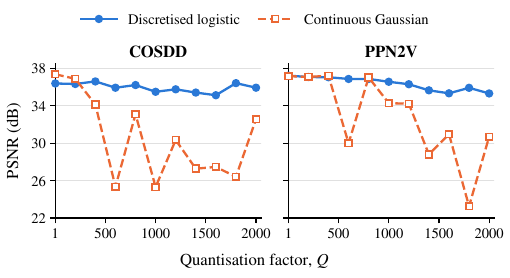}
    \caption{Effect of simulated coarse quantisation on denoising performance.
Finely quantised, low-SNR \textit{Mouse nuclei} images were divided by a quantisation factor $Q$ and rounded, $\mathbf{x}_{\mathrm{coarse}} = \mathrm{round}[\mathbf{x}_{\mathrm{fine}}/Q]$, which reduces the number of grey levels without approaching the detection lower bound. PSNR is computed against the average of all noisy images.
With the discretised logistic noise model, COSDD (left) and PPN2V (right) perform consistently across all $Q$. With the continuous Gaussian noise model, performance degrades and becomes erratic as $Q$ increases.}
    \label{fig:simulated}
\end{figure}
}
 
\begin{document}
%
\maketitle

\begin{abstract}
Unsupervised deep learning-based denoisers can accurately remove microscopy
noise with only unpaired, noisy training images. To that end, an explicit noise
model is trained within an image reconstruction task, which incentivises a
separation of noise and signal. Existing noise models assume pixel intensities
to be continuous, unbounded random variables, which is reasonable for
high-photon settings.
However, we find that for low-intensity settings, which would arguably benefit
most from denoising, this assumption leads to degraded results as pixel
intensities take on a narrow range of discrete values close to the detection
lower bound.
In this paper, we show that we can relax this assumption by replacing the
Gaussian distributions commonly used to model noisy pixel intensities with
discretised logistic distributions, thus allowing the modelling of bounded,
discrete intensities.
We demonstrate the problem and our proposed solution on two state-of-the-art
denoisers (COSDD, PPN2V) and show that our model enables superior denoising of
low-intensity microscopy data.

\end{abstract}


\section{Introduction}
\label{sec:intro}


In-vivo fluorescence microscopy often operates in a low-photon regime.
Live samples are sensitive to phototoxicity and photobleaching, and short pixel dwell times are required to capture fast dynamics.
These factors limit excitation power and the number of photons collected per pixel.
Signal intensities are therefore weak relative to noise from the random nature of photons and the detector's electronics.

Deep learning-based denoisers are now commonly used to estimate the clean signal underlying noisy observations.
The data requirements for training denoisers have been reduced by the development of unsupervised learning-based denoisers that require only unpaired noisy observations.
These are well suited to imaging of dynamic subjects, where truly paired data can be impossible to obtain.

Unlike supervised denoisers~\cite{weigert2018content}, which require paired images, or self-supervised denoisers~\cite{krull2019noise2void}, which require blind spots, unsupervised learning denoisers utilise a noise model -- a probability distribution of noisy pixel intensities for given signal intensities.
With an accurate noise model, the performance of unsupervised denoisers is comparable to paired-image denoisers on a range of modalities~\cite{prakash2020fully, salmon2025unsupervised, salmon2023direct}.
However, we find that a common parametrisation of noise models is poorly suited to data with very weak signal intensities, and leads to poor denoising performance.

The common parametrisation is to model noisy pixel intensities with a mixture of Gaussian distributions.
This makes the assumption that pixel intensities are continuous, unbounded random variables.
In microscopy, pixel intensities are integer values greater than or equal to the black level, making them discrete and bounded variables.
In low-intensity, in-vivo microscopy, where a significant portion of pixel intensities take on a short range of values close to the black level, a Gaussian model's assumptions are broken severely enough that denoising performance is negatively impacted.




To overcome this limitation, we replace the mixture of Gaussian distributions with a mixture of discretised logistic distributions, which assigns probability mass to discrete values within a specified range.
Using Correlated and Signal-Dependent Denoising (COSDD)~\cite{salmon2025unsupervised}, a recently developed unsupervised denoiser for row-correlated noise, and Parametric Probabilistic Noise2Void (PPN2V)~\cite{prakash2020fully}, an extension of blind-spot denoising, we show that this improves the performance of unsupervised denoisers on low-intensity, in-vivo data.



\section{Method}
\FigVisResults

\subsection{Unsupervised Denoisers}

We consider two unsupervised denoisers with two different approaches to noise modelling.
COSDD~\cite{salmon2025unsupervised} is a hierarchical variational autoencoder (VAE) whose decoder, $p_\theta(\mathbf{x}|\mathbf{z})$, serves as its noise model.
The decoder is conditioned on a latent variable, $\mathbf{z}$, that encodes the signal, and it factorises as 
\begin{equation}
    p_\theta(\mathbf{x}|\mathbf{z})
    = \prod_{i=1}^{N} \prod_{j=1}^{M} 
    p_\theta(x_{i,j}|\mathbf{z}, x_{i,<j}),
\end{equation}
where $x_{i,j}$ is the pixel in the $i$th row and the $j$th column of noisy image $\mathbf{x}$, $x_{i,<j}$ is all the pixels in the $i$th row of the columns preceding $j$, and images have $N$ rows and $M$ columns of pixels.
This factorisation enables modelling, and therefore removal, of row-correlated noise.

PPN2V~\cite{prakash2020fully}, by contrast, conditions its noise model directly
on the signal $s_{i,j}$ and treats pixels as independent given the signal, giving the noise model $p_\theta(x_{i,j}|s_{i,j})$.

Both methods model the distribution of a noisy pixel $x_{i,j}$ as a mixture of
$K$ Gaussians,
\begin{equation}
  p_\theta(x_{i,j} \mid c) = \sum_{k=1}^{K} \pi_k \,
  \mathcal{N}\!\left(x_{i,j};\, \mu_k, \sigma_k^2\right),
  \label{eq:gmm}
\end{equation}
where $c = (\mathbf{z}, x_{i,<j})$ for COSDD and $c = s_{i,j}$ for PPN2V, and
$\mathcal{N}$ is the Gaussian probability density function. 
In COSDD, the mixture weights $\pi_k$, means $\mu_k$ and standard deviations $\sigma_k$ are outputs of a neural network. 
In PPN2V, they are polynomial functions of $s_{i,j}$. 
PPN2V's authors found that this Gaussian mixture outperformed the histogram-based noise model of the original Probabilistic Noise2Void~\cite{krull2020probabilistic}.

\subsection{Discretised Noise Model}
\label{sec:discnm} 

A mixture of Gaussians has been shown to model imaging noise well~\cite{prakash2020fully}.
However, it makes the assumption that pixels are continuous, unbounded variables.
In low-light imaging situations, there may be many pixel intensities that span few grey levels above the black level.
We refer to these images as \emph{coarsely quantised}.
For these data, a continuous density places probability mass both between and beyond valid values.

To improve noise modelling performance, and therefore unsupervised denoising performance, we parametrise noise models with a mixture of discretised logistic distributions~\cite{salimans2017pixelcnn}, which assigns probability mass directly to each of the discrete values a pixel can take and has bounded support.

For pixels quantised into bins of width $\Delta$, the probability of an intensity within the sensor's limits is
the integral of a logistic density over the bin $[x_{i,j}-\Delta/2,\; x_{i,j}+\Delta/2]$, which has a closed form
in terms of the logistic cumulative distribution function (CDF) and is therefore tractable and differentiable.
Unlike the continuous Gaussian, the discretised distribution assigns probability mass only to the finite set of intensities, $x_{i,j}\in\{x_{\min},\,x_{\min}+\Delta,\,\dots,\,x_{\max}\}$, that a sensor can record.
This is achieved by making the lowest and highest bins absorb the tails of the underlying density. 
The probability mass function is therefore

\begin{equation}
\label{eq:dld}
\begin{aligned}
&p^{\mathrm{D}}_\theta(x_{i,j}\mid c)
= \\
&\sum_{k=1}^{K}\pi_k
\begin{cases}
F_k\!\left(x_{\min}+\frac{\Delta}{2}\right) & x_{i,j}=x_{\min},\\[4pt]
1-F_k\!\left(x_{\max}-\frac{\Delta}{2}\right) & x_{i,j}=x_{\max},\\[4pt]
F_k\!\left(x_{i,j}+\frac{\Delta}{2}\right)-F_k\!\left(x_{i,j}-\frac{\Delta}{2}\right) & \text{otherwise},
\end{cases}
\end{aligned}
\end{equation}

where $F_k(x)=\mathrm{sigm}\!\left(\frac{x-\mu_k}{\sigma_k}\right)$ is the CDF of the $k$th
logistic component and $\mathrm{sigm}$ is the logistic sigmoid. 
The mixture weights $\pi_k$, locations $\mu_k$ and scales $\sigma_k$ are functions of $c$, parametrised by a convolutional neural network for COSDD and a polynomial for PPN2V.

In principle, the CDF of the Gaussian, $\Phi$, could be used to create a discretised Gaussian in the same way.
However, we find that this sometimes leads to diverged training (Tab.~\ref{tab:cosddpsnr}, Tab.~\ref{tab:n2vpsnr}), even with precautions against numerical instability.

\newcommand\TabCOSDD{
\begin{table}[t]
  \centering
  \caption{SI-PSNR (dB, higher is better) of \textit{COSDD} on three coarsely quantised two-photon datasets, comparing three strategies for modelling pixel intensities (continuous (C), dequantised (Dq), discretised (D)), each with Gaussian (G) and logistic (L) mixture components. Best result
per dataset in \textbf{bold}. Failed: training
diverged with NaN losses.}
  \label{tab:cosddpsnr}
    \begin{tabular}{@{}lccccccc@{}} \toprule
     & \multicolumn{2}{c}{C} & \multicolumn{2}{c}{Dq} & \multicolumn{2}{c}{D} \\ \cmidrule(r){2-3} \cmidrule(r){4-5}  \cmidrule(r){6-7}
    Dataset & G & L & G & L & G & L  \\ \midrule
    Dendrite & 23.85 & 23.95 & 23.86 & 23.93 & 24.21 & \textbf{24.26} \\
    Soma & 26.94 & 27.10 & 26.72 & 27.03 & Failed & \textbf{27.42} \\
    Myeloid & 19.47 & 19.24 & 19.18 & 19.17 & Failed & \textbf{19.80} \\
    \bottomrule
    \end{tabular}
\end{table}
}

\newcommand\TabPPNV{
\begin{table}[t]
  \centering
  \caption{SI-PSNR (dB, higher is better) of \textit{PPN2V} on three coarsely quantised two-photon datasets, comparing three strategies for modelling pixel intensities (continuous (C), dequantised (Dq), discretised (D)), each with Gaussian (G) and logistic (L) mixture components. Best result
per dataset in \textbf{bold}. Failed: training
diverged with NaN losses.}
  \label{tab:n2vpsnr}
    \begin{tabular}{@{}lccccccc@{}} \toprule
     & \multicolumn{2}{c}{C} & \multicolumn{2}{c}{Dq} & \multicolumn{2}{c}{D} \\ \cmidrule(r){2-3} \cmidrule(r){4-5}  \cmidrule(r){6-7}
    Dataset & G & L & G & L & G & L  \\ \midrule
    Dendrite & 23.48 & 23.53 & 23.51 & 23.60 & 23.61 & \textbf{23.64} \\
    Soma & 26.38 & 26.14 & 26.23 & 26.22 & 26.56 & \textbf{26.62} \\
    Myeloid & 18.89 & 18.81 & 18.84 & 18.84 & Failed & \textbf{19.56} \\
    \bottomrule
    \end{tabular}
\end{table}
}

\newcommand\TabCutoff{

\begin{table}[h]
  \centering
  \caption{PSNR (dB) of COSDD with the continuous Gaussian and discretised
logistic noise models on the Mouse nuclei dataset after simulated coarse
quantisation, $x_{\mathrm{coarse}} = \mathrm{round}[x_{\mathrm{fine}}/Q]$.}
  \label{tab:cutoff}
    \begin{tabular}{@{}lcccc@{}} \toprule
     & \multicolumn{4}{c}{Quantisation factor} \\
     \cmidrule(r){2-5}
    Noise model & 1 & 10 & 100 & 1000 \\ \midrule
    Discretised Logistic & 36.01 & 36.13 & 36.10 & 35.75 \\ \midrule
    Continuous Gaussian & 35.66 & 36.13 & 35.77 & 29.96 \\
    \bottomrule
    Grey levels & & & & 
    \end{tabular}
\end{table}
} 
\section{Experiments}
\subsection{Datasets}
We compare our proposed noise modelling approach to baselines using three coarsely quantised, low signal-to-noise ratio (SNR) two-photon microscopy datasets with high-SNR reference images available: \emph{Myeloid}~\cite{Gizowski2025.09.02.673859} -- volumetric time-series imaging of microglia-like myeloid cells, and \emph{Dendrite}~\cite{li2021reinforcing} and \emph{Soma}~\cite{li2021reinforcing}.
Figure~\ref{fig:visresults} shows histograms of observed noisy pixel intensities for the median signal intensity in each dataset.

The two-photon microscopy datasets have row-correlated noise.
However, the \emph{Dendrite} and \emph{Soma} datasets were made publicly available after undergoing motion correction, which altered the noise, introducing correlations along vertical and diagonal axes.
We therefore subsample these datasets with a stride of 2 to break up the spurious structures.
This renders the noise in \emph{Dendrite} unstructured, while \emph{Soma} retains horizontal structure.

The motion correction applied to \emph{Dendrite} and \emph{Soma} also randomly altered the black level of each image slice.
We therefore found the minimum observed value of each slice, found the highest among those minima, and clamped all slices up to that value.
Each slice was already clipped at its own minimum by the released processing.

\emph{Myeloid}'s training set consists of 16 volumetric time series and its test set consists of 4 volumetric time series.
High-SNR reference images in the test set were made by recording a time series with alternation between high and low laser power at every frame.

COSDD denoised \emph{Myeloid} in 3D and \emph{Dendrite} and \emph{Soma} in 2D; PPN2V denoised all datasets in 2D.


\subsection{Implementation}

All variants of COSDD were trained with the Direct Denoiser~\cite{salmon2023direct}, a strategy for increasing the speed and accuracy of inference for generative denoisers.

The noise models of COSDD and PPN2V used $K=8$ and $K=3$ components in their mixture models, respectively.


COSDD was trained with $256\times256$ pixel patches for the two-dimensional datasets and $4\times256\times256$ pixel patches for the three-dimensional \emph{Myeloid}.
A batch size of 16 was used with 10,000 optimiser steps.
PPN2V was trained with the same hyperparameters as in its original publication~\cite{prakash2020fully}.

To denoise structured noise, PPN2V was given an extended blind spot in the same way as Structured Noise2Void~\cite{broaddus2020removing}.

\subsection{Discrete Noise Modelling Strategies}
\label{sec:strategies}
\TabCOSDD
\TabPPNV
We compare three strategies for parametrising a noise model.
The effect of each strategy on denoising performance for coarsely quantised images was evaluated using COSDD and PPN2V.

\emph{Continuous (C)}
is the baseline strategy.
Here, $p_\theta(x_{i,j}|c)$ is a mixture of probability density functions with continuous support.

\emph{Dequantised (Dq)} 
is an approach used in the literature to model discrete pixel intensities with continuous distributions~\cite{dinh2016density}.
Pixel intensities are made continuous by adding uniform noise sampled from the range $[-\Delta/2,\; \Delta/2]$.
We then evaluate continuous probability density functions at the noised pixel intensities.

\emph{Discretised (D)} is our proposed approach.
Here, $p_\theta(x_{i,j}|c)$ is a mixture of probability mass functions with discrete support.
Probability mass is computed by integrating a probability density function over one bin width around the pixel intensity, as in Eq.~\ref{eq:dld}.

For all three strategies we apply both the Gaussian probability density function (G) and the logistic density function (L), giving six variants.
For the Discretised Gaussian, the CDF $\Phi$ is computed with PyTorch's
\texttt{special.log\_ndtr}.
Furthermore, since subtracting two CDF values cancels when they are close, we use the symmetry $\Phi(u)-\Phi(l) = \Phi(-l)-\Phi(-u)$ to move bins above the component mean into the lower tail, where $\log{\Phi}$ keeps its relative precision. 
Here $l$ and $u$ are the bin edges standardised by $\mu_k$ and $\sigma_k$. 
We then compute the log of the difference of the two CDFs from their logs with \texttt{expm1}, without leaving log space. 
For bins that are narrow relative to the component scale, where even this loses precision, we approximate the bin mass by the density at the bin centre times the bin width, with a second-order correction. 
All bin masses, for both the logistic and the Gaussian, are computed in single precision, with scales bounded below.

The results of this experiment can be found in Tab.~\ref{tab:cosddpsnr}, Tab.~\ref{tab:n2vpsnr} and Fig.~\ref{fig:visresults}.
The Scale-Invariant Peak Signal-to-Noise Ratio (SI-PSNR) metric from the CAREamics~\cite{careamics} library was used to compare denoised images to their high SNR reference images.

\subsection{Simulated Coarse Quantisation}
\FigSimulated
We took the finely quantised, low-SNR \emph{Mouse nuclei} dataset~\cite{prakash2020fully}, which has intensities far above the black level, and simulated coarsely quantised imaging by dividing original images, $\mathbf{x}_{\mathrm{fine}}$, by a quantisation factor, $Q$, and rounding them to the nearest integer:
$
    \mathbf{x}_{\mathrm{coarse}}=\mathrm{round}[\mathbf{x}_{\mathrm{fine}}/Q].
$
This experiment isolates the effect of coarse quantisation from black-level-bounding, as $\mathbf{x}_\mathrm{coarse}$ does not approach the lower bound.
High-SNR ground truth for these images is obtained by averaging them because all images in the dataset contain the same underlying signal.

The standard continuous Gaussian noise model and the discretised logistic noise model were used to denoise the dataset at different quantisation factors: $Q\in\{1, 200, 400, ..., 2000\}$, using both COSDD and PPN2V.
PSNR of results for both noise models at each quantisation factor is plotted in Fig.~\ref{fig:simulated}.


\section{Discussion}

Figure~\ref{fig:visresults} shows that COSDD with a discretised logistic distribution noise model recovers the most detail, while COSDD with the standard continuous Gaussian noise model produces over-smoothed images.
PPN2V improves when using the discretised logistic noise model, indicating that a continuous Gaussian impacted performance, although denoised images are still missing structures. 
Our proposed noise modelling approach also achieves a higher SI-PSNR than all other strategies (Tab.~\ref{tab:cosddpsnr}, Tab.~\ref{tab:n2vpsnr}), improving on the original continuous Gaussian noise model by 0.33--0.48\,dB for COSDD and 0.16--0.67\,dB for PPN2V.

Regarding the other noise modelling strategies,
simply replacing the continuous Gaussian density with a continuous logistic density had an inconsistent effect on SI-PSNR, and while dequantisation accounts for the discreteness of pixel values, it led to no consistent improvement over the baseline.
Where the discretised Gaussian trained successfully, it performed close to the discretised logistic.
These results indicate that discretisation is the source of improvement rather than the choice of component distribution, and dequantisation either places too much mass beyond the lower limit or introduces other modelling difficulties. 
Training failures occurred with the discretised Gaussian despite the stabilisation described in Sec.~\ref{sec:strategies},
whereas the logistic's closed-form log-probability trained reliably on every dataset, making it the practical choice.

The simulated quantisation experiment (Fig.~\ref{fig:simulated}) isolates the number of grey levels as being a challenge for the continuous Gaussian noise model.
Beyond $Q=500$, PSNR for the continuous Gaussian becomes unstable, while the discretised logistic stayed relatively constant across all quantisation factors and was less than 1\,dB worse than the continuous Gaussian on the finely quantised data. 

As the histograms in Fig.~\ref{fig:visresults} show, the datasets used here contain pixels clipped at the lower detection limit.
This is undesirable but common in practice.
The discretised noise model handles clipping by treating clipped pixels as censored
observations, while the continuous Gaussian is misspecified where clipped pixels accumulate.
This is one plausible reason why the continuous
Gaussian underperforms on these data.
However, for either model, denoised output will be biased because noise is no longer zero-mean, which is another assumption unsupervised denoisers make.
Correcting the bias requires modelling how the noise is spread beyond the clip level, which we leave for future work.
\section{Compliance with Ethical Standards}
For the \emph{Myeloid} dataset, all animal care and procedures complied with the Animal Welfare Act and were in accordance with institutional guidelines and approved by the Institutional Animal Care and Use Committee of Calico Life Sciences LLC.

\section{Conflict of Interest}
Benjamin Salmon and Jan Funke are employees of Fondazione Human Technopole.
Claire Gizowski and Oliver Hahn are employees of Calico Life Sciences LLC.

\bibliographystyle{IEEEbib}
\bibliography{strings,refs}

@article {Gizowski2025.09.02.673859,
	author = {Gizowski, Claire and Popova, Galina and Shin, Heather and Mader, Marius M and Craft, Wendy and Kong, Wenjun and Shibuya, Yohei and Wranik, Bernd J and Fu, Yuheng C and Depp, Constanze and Lin, Tzuhua D and Martin-McNulty, Baby and Yoo, Yongjin and Tai, Po-Han and Hingerl, Maximilian and Leung, Kayla and Atkins, Micaiah and Fong, Nicole and Jogran, Devyani and Wendorff, Agnieszka and Hendrickson, David and Gillich, Astrid and Chang, Andy and Stevens, Beth and Wernig, Marius and Hahn, Oliver},
	title = {Heterochronic myeloid cell replacement reveals the local brain environment as key driver of microglia aging},
	elocation-id = {2025.09.02.673859},
	year = {2025},
	doi = {10.1101/2025.09.02.673859},
	publisher = {Cold Spring Harbor Laboratory},
	URL = {https://www.biorxiv.org/content/early/2025/09/07/2025.09.02.673859},
	eprint = {https://www.biorxiv.org/content/early/2025/09/07/2025.09.02.673859.full.pdf},
	journal = {bioRxiv}
}

@inproceedings{salmon2025unsupervised,
  title={Unsupervised denoising for signal-dependent and row-correlated imaging noise},
  author={Salmon, Benjamin and Krull, Alexander},
  booktitle={2025 IEEE/CVF Winter Conference on Applications of Computer Vision (WACV)},
  pages={2379--2389},
  year={2025},
  organization={IEEE}
}

@inproceedings{prakash2020fully,
  title={Fully unsupervised probabilistic noise2void},
  author={Prakash, Mangal and Lalit, Manan and Tomancak, Pavel and Krull, Alexander and Jug, Florian},
  booktitle={2020 IEEE 17th International Symposium on Biomedical Imaging (ISBI)},
  pages={154--158},
  year={2020},
  organization={IEEE}
}

@article{salimans2017pixelcnn,
  title={Pixelcnn++: Improving the pixelcnn with discretized logistic mixture likelihood and other modifications},
  author={Salimans, Tim and Karpathy, Andrej and Chen, Xi and Kingma, Diederik P},
  journal={arXiv preprint arXiv:1701.05517},
  year={2017}
}

@article{li2021reinforcing,
  title={Reinforcing neuron extraction and spike inference in calcium imaging using deep self-supervised denoising},
  author={Li, Xinyang and Zhang, Guoxun and Wu, Jiamin and Zhang, Yuanlong and Zhao, Zhifeng and Lin, Xing and Qiao, Hui and Xie, Hao and Wang, Haoqian and Fang, Lu and others},
  journal={Nature methods},
  volume={18},
  number={11},
  pages={1395--1400},
  year={2021},
  publisher={Nature Publishing Group US, New York}
}

@inproceedings{salmon2023direct,
  title={Direct unsupervised denoising},
  author={Salmon, Benjamin and Krull, Alexander},
  booktitle={2023 IEEE/CVF International Conference on Computer Vision Workshops (ICCVW)},
  pages={3840--3847},
  year={2023},
  organization={IEEE}
}

@inproceedings{krull2019noise2void,
  title={Noise2void-learning denoising from single noisy images},
  author={Krull, Alexander and Buchholz, Tim-Oliver and Jug, Florian},
  booktitle={2019 IEEE/CVF conference on computer vision and pattern recognition (CVPR)},
  pages={2124--2132},
  year={2019},
  organization={IEEE}
}

@inproceedings{broaddus2020removing,
  title={Removing structured noise with self-supervised blind-spot networks},
  author={Broaddus, Coleman and Krull, Alexander and Weigert, Martin and Schmidt, Uwe and Myers, Gene},
  booktitle={2020 IEEE 17th international symposium on biomedical imaging (ISBI)},
  pages={159--163},
  year={2020},
  organization={IEEE}
}

@article{dinh2016density,
  title={Density estimation using real nvp},
  author={Dinh, Laurent and Sohl-Dickstein, Jascha and Bengio, Samy},
  journal={arXiv preprint arXiv:1605.08803},
  year={2016}
}

@article{weigert2018content,
  title={Content-aware image restoration: pushing the limits of fluorescence microscopy},
  author={Weigert, Martin and Schmidt, Uwe and Boothe, Tobias and M{\"u}ller, Andreas and Dibrov, Alexandr and Jain, Akanksha and Wilhelm, Benjamin and Schmidt, Deborah and Broaddus, Coleman and Culley, Si{\^a}n and others},
  journal={Nature methods},
  volume={15},
  number={12},
  pages={1090--1097},
  year={2018},
  publisher={Nature Publishing Group US, New York}
}

@article{krull2020probabilistic,
  title={Probabilistic noise2void: Unsupervised content-aware denoising},
  author={Krull, Alexander and Vi{\v{c}}ar, Tom{\'a}{\v{s}} and Prakash, Mangal and Lalit, Manan and Jug, Florian},
  journal={Frontiers in Computer Science},
  volume={2},
  pages={5},
  year={2020},
  publisher={Frontiers Media SA}
}

@misc{careamics,
  author       = {{CAREamics team} and Ashesh and Carrara, Federico and Croft, Melisande
                  and Deschamps, Joran and Galinova, Vera and Zubarev, Igor},
  title        = {{CAREamics}: Toolbox for running {N2V} and friends},
  howpublished = {\url{https://github.com/CAREamics/careamics}},
  note         = {Version 0.3.5},
  year         = {2026}
}

\end{document}